\documentclass[letterpaper]{article} % DO NOT CHANGE THIS
\usepackage{aaai2027}  % DO NOT CHANGE THIS
\usepackage[hyphens]{url}  % DO NOT CHANGE THIS
\usepackage{graphicx} % DO NOT CHANGE THIS
\usepackage{natbib}  % DO NOT CHANGE THIS AND DO NOT ADD ANY OPTIONS TO IT
\usepackage{caption} % DO NOT CHANGE THIS AND DO NOT ADD ANY OPTIONS TO IT
\usepackage{algorithm}
\usepackage{algorithmic}

\usepackage{newfloat}
\usepackage{listings}
\DeclareCaptionStyle{ruled}{labelfont=normalfont,labelsep=colon,strut=off} % DO NOT CHANGE THIS
\floatstyle{ruled}
\newfloat{listing}{tb}{lst}{}
\floatname{listing}{Listing}

\usepackage{booktabs}
\usepackage{amsmath}
\usepackage{amssymb}

\title{Controlled Rate Editing in Time-Series Foundation Model Representations}
\author {
    Alessandro Pagani\textsuperscript{\rm 1},
    Marco Cominelli\textsuperscript{\rm 2},
    Liying Han\textsuperscript{\rm 3},
    Gaofeng Dong\textsuperscript{\rm 3},
    Sergio Benini\textsuperscript{\rm 1},\\
    Francesco Gringoli\textsuperscript{\rm 1},
    Mattia Savardi\textsuperscript{\rm 1},
    Mani B. Srivastava\textsuperscript{\rm 3},
    Trevor Bihl\textsuperscript{\rm 4},
    Erik P. Blasch\textsuperscript{\rm 5},\\
    Daniel O. Brigham\textsuperscript{\rm 5},
    Kara Combs\textsuperscript{\rm 5},
    Lance M. Kaplan\textsuperscript{\rm 6}, 
    and Federico Cerutti\textsuperscript{\rm 1, 7, 8, 9}
}
\affiliations {
    \textsuperscript{\rm 1}University of Brescia, Italy.\\
    \textsuperscript{\rm 2}Politecnico di Milano, Italy. \\
    \textsuperscript{\rm 3}University of California, Los Angeles, USA. \\
    \textsuperscript{\rm 4}Metro State University, Minneapolis, MN, USA. \\
    \textsuperscript{\rm 5}Air Force Research Laboratory, USA. \\
    \textsuperscript{\rm 6}US Army DEVCOM Army Research Laboratory, USA. \\
    \textsuperscript{\rm 7}Cardiff University, UK. \\
    \textsuperscript{\rm 8}University of Southampton, UK. \\
    \textsuperscript{\rm 9}Imperial College London, UK. \\
    
    alessandro.pagani@unibs.it, marco.cominelli@polimi.it, liying98@ucla.edu, gfdong@ucla.edu, sergio.benini@unibs.it, francesco.gringoli@unibs.it, mattia.savardi@unibs.it, mbs@ucla.edu, bihlt@ohio.edu, erik.blasch.1@us.af.mil,
    daniel.brigham@us.af.mil, kara.combs.1@us.af.mil, lance.m.kaplan.civ@army.mil, federico.cerutti@unibs.it
    
}

\begin{document}

\maketitle

\begin{abstract}
Time-series foundation models can produce accurate forecasts without revealing whether interpretable temporal attributes are accessible to controlled intervention. We study this question through Property Editing in Time-Series Foundation Model Representations (PETS-FMR): dominant frequency in synthetic sinusoids and heart rate in synthetic electrocardiograms (ECGs). A decoder-conditioned $\beta$-variational autoencoder reconstructs a frozen model's hidden state from a continuous residual code and categorical conditioning embeddings. Replacing the rate embedding while retaining the residual code provides a mechanism for controlling the downstream output rate. Results from controlled experiments are presented with Chronos-2, TimesFM, and Sundial. Sinusoidal frequency transitions produce mean shifts close to the expected value across all three models. Similarly for synthetic ECGs, Chronos-2 and TimesFM produce the expected heart-rate shifts in beats per minute (BPM). Frequency probes on Chronos-2 recover the rate label from original and reconstructed hidden states with near-perfect accuracy, while the evaluated residual-code probe performs near chance. Together, these results support representation editing as a diagnostic of rate controllability, while distinguishing decodability from intervention effects and identifying the limits of synthetic, discrete-rate evaluation.
\end{abstract}

\section{Introduction}
\label{sec:intro}

Foundation models, first advanced in natural language processing through the Transformer architecture, have since been extended to images, audio, biological sequences, and time series \cite{vaswani2017attention, 10.1093/bioinformatics/btab083, gong2021astaudiospectrogramtransformer, garza2024timegpt1}. Recent time-series foundation models aim to learn general-purpose temporal representations transferable across datasets and domains \cite{pmlr-v235-das24c, liu2025sundial, ansari2025chronos2}. However, strong predictive performance does not guarantee that these models learn or use interpretable temporal knowledge: information may be decodable from hidden states without being behaviorally or causally relevant \cite{hewitt-liang-2019-designing, belinkov-2022-probing, geiger2021causal,pagani2026chronos}. Understanding these models, therefore, requires identifying not only whether properties such as frequency and rate are represented, but also whether they functionally influence predictions.

In this work, we introduce a representation-level property editor \(E_R\), implemented as a decoder-conditioned \(\beta\)-VAE \cite{higgins2017beta}. The editor decomposes a hidden representation into categorical embeddings associated with selected properties and a continuous latent variable intended to preserve the remaining signal information.
The forecasting backbone remains frozen, while the editor is trained on labeled hidden representations from the synthetic training set.
During an intervention, the continuous component is held fixed while one or more categorical property labels are replaced with target values. The edited representation is then passed through the remaining layers of the pretrained forecasting model. This Property Editing in Time-Series Foundation Model Representations (PETS-FMR) setup separates two research questions: \textit{probing} tests
whether a property is decodable from a hidden state, and \textit{interventions} test whether the trained editor can alter the corresponding output property while holding the residual code fixed.

We evaluate the PETS-FMR framework using controlled source-to-target interventions on sinusoidal signals and synthetic ECG signals. We study Chronos-2, TimesFM, and Sundial \cite{pmlr-v235-das24c, liu2025sundial, ansari2025chronos2}. For sinusoids, edits to dominant frequency produce the expected output shifts across all three models. For synthetic ECG signals, we evaluate Chronos-2 and TimesFM because Sundial does not reliably reconstruct the more complex morphology in the zero-shot setting. Heart-rate interventions produce the expected changes in beats per minute (BPM) while visually retaining much of the original waveform morphology. Probing analyses further show that the controlled labels are readily recoverable from the original and reconstructed representations but remain near chance in the residual continuous latent variable under the evaluated probe.

Our key contributions are as follows:
\begin{itemize}
\item We introduce a controlled representation-editing framework based on position-specific, decoder-conditioned $\beta$-VAEs for testing whether interpretable temporal properties are decodable and editable through a learned intervention in frozen time-series foundation models.
\item We demonstrate effective targeted edits of sinusoidal frequency and ECG heart rate across multiple pretrained forecasting models.
\item We analyze the editor's latent structure and find that the controlled labels remain recoverable from the original and reconstructed representations but are not readily recoverable from the residual latent variable under our probing protocol.
\end{itemize}

\section{Related Work}
\label{sec:related_work}

Representation-level interventions have been used both as diagnostic tools for understanding neural models and as mechanisms for controlling their behavior \citep{geiger2021causal,geiger2024das,gat2022latent,subramani2022steering,turner2023activation,zou2023representation}. We organize this literature along a progression from \textit{concept ablation}, which removes information from representations in order to test its causal relevance \citep{ravfogel2020null,belrose2023leace,casademunt2025caft}, to more general \textit{property-editing} methods that set, remove, or bias hidden states toward desired human-interpretable properties \citep{hernandez2024remedi,wu2024reft,kong2024recontrol,rimsky2024caa,stolfo2025instruction,lee2025cast}.

\paragraph{Concept ablation and erasure.}
Concept ablation is a natural starting point for representation-level interventions. Given a hidden state \(h^{(k)}\), an input \(x\), and a human-interpretable property \(R(x)=r\), it asks whether information about \(R\) that is decodable from \(h^{(k)}\) is also causally relevant to model behavior. A common approach is concept erasure, where an ablation map \(A_R\) removes information about \(R\), and downstream effects are measured. INLP removes linearly decodable attributes by iteratively training classifiers and projecting representations onto their null spaces \cite{ravfogel2020null}, while LEACE provides a closed-form affine erasure map that minimizes distortion subject to removing linearly decodable concept information \cite{belrose2023leace}. Such projection-based interventions are useful because they are simple, model-agnostic, and applicable to frozen representations, with recent uses in fine-tuning and causal analysis of
latent features \cite{casademunt2025caft,pagani2026chronos}. However, erasure is inherently destructive and cannot steer toward desired states.

\paragraph{Activation steering and representation engineering.}
Activation steering moves from removal to control by modifying hidden states during the forward pass to bias model behavior toward a desired property. A common linear form is
$
    E_R(h^{(k)}, r') = h^{(k)} + \alpha v_{R,r'},
$
where \(v_{R,r'}\) is a steering direction for the target state \(r'\) and \(\alpha\) controls edit strength. Early work showed that frozen language models can be steered by adding vectors in hidden space \cite{subramani2022steering}. Activation Addition derives such vectors from contrastive prompt pairs \cite{turner2023activation}, while Contrastive Activation Addition averages positive--negative activation differences over behavior datasets \cite{rimsky2024caa}. Representation engineering broadens this view by treating population-level representations as objects for monitoring and manipulating model states \cite{zou2023representation}. Recent work further studies instruction-specific steering, conditional refusal, and failure modes of contrastive activation engineering \cite{stolfo2025instruction,lee2025cast,hao2025cae}. Unlike ablation, steering is constructive because it aims to induce a target behavior, but its directions can be approximate and may produce side effects when the target property is entangled with other latent factors.

\paragraph{Causal abstraction and latent editing.}
Prior work on causal abstraction formalizes the conditions under which a property \(R\) is implemented by a neural representation. Interchange interventions test whether replacing an aligned neural variable matches an intervention in a causal model \cite{geiger2021causal}, while Distributed Alignment Search extends this idea to learned distributed subspaces \cite{geiger2024das}. Related latent editing methods learn interventions directly in representation space: latent-space interventions expose hidden concepts by modifying latent variables \cite{gat2022latent}, REMEDI maps natural-language facts to hidden-state edits \cite{hernandez2024remedi}, ReFT learns task-specific interventions on frozen representations \cite{wu2024reft}, and Re-Control frames editing as test-time control in hidden state space \cite{kong2024recontrol}.

\paragraph{Conditional generative models and disentanglement.}
Complementing intervention-based approaches to latent editing, generative representation-learning methods seek to organize latent spaces so that meaningful properties can be controlled through specific variables or subspaces. Conditional variational autoencoders extend VAEs by conditioning inference and generation on observed attributes, enabling structured and controllable variation in latent-variable models \cite{sohn2015learning}. The \(\beta\)-VAE encourages factorized representations by increasing the weight of the latent KL regularizer \cite{higgins2017beta}, while FactorVAE, \(\beta\)-TCVAE, and DIP-VAE more directly penalize statistical dependence or constrain the aggregated posterior \cite{kim2018disentangling,chen2018isolating,kumar2018variational}. These objectives provide practical mechanisms for separating a target property from residual variation, although purely unsupervised disentanglement is not generally identifiable without additional supervision or inductive assumptions \cite{locatello2019challenging}.

\paragraph{Time-series foundation models.}
We consider three pretrained time-series foundation models. \textbf{TimesFM} is a decoder-only model for time-series forecasting, based on a patched-decoder architecture and pretrained on a large corpus of time-series data, with strong zero-shot forecasting performance across diverse datasets \cite{pmlr-v235-das24c}. \textbf{Sundial} is a family of time-series foundation models that uses a flow-matching-based TimeFlow loss to model continuous-valued time series without discrete tokenization, supporting both point and probabilistic zero-shot forecasting \cite{liu2025sundial}. \textbf{Chronos-2} extends pretrained time-series forecasting to univariate, multivariate, and covariate-informed settings in a zero-shot manner through in-context learning and group attention \cite{ansari2025chronos2}.

\paragraph{Novelty and distinction from prior work.}
Existing methods do not directly address controlled, property-specific editing in pretrained time-series foundation models. Erasure cannot set a property to a target value, while linear steering may affect correlated attributes. Our PETS-FMR framework instead represents selected rate-related properties through categorical embeddings \(c\) and aims to preserve the remaining signal information in a continuous latent variable. PETS-FMR enables source-to-target edits while holding the residual component fixed and evaluating both target control and non-target preservation.

\section{Problem Formulation}
\label{sec:problem_formulation}

Let \(h^{(k)} \in \mathcal{H}_k\) denote the hidden representation at layer \(k\), and let \(R\) be a human-interpretable property function, with \(R(x)=r\). We define a property editor as
\begin{equation}
    \tilde{h}^{(k)} = E_R\!\left(h^{(k)},r'\right),
    \qquad
    E_R:\mathcal{H}_k \times \mathcal{R} \rightarrow \mathcal{H}_k,
    \label{eq:property-edit}
\end{equation}
where \(r' \in \mathcal{R}\) is the desired target state. The edited representation is passed through the remaining frozen layers, producing \(\tilde{x}\), the model-generated output time series. An intervention is successful when
\begin{equation}
    R(\tilde{x}) \approx r',
\end{equation}
while non-target properties remain stable. Depending on the property, \(R(\tilde{x})\) is evaluated directly using a signal-processing statistic or through an independent classifier.

A successful controlled edit shows that the trained editor can modify the selected property in the hidden representation and thereby alter the downstream output. Evidence that the property is already encoded in \(h^{(k)}\) is provided through probing. The editor should modify the selected property while preserving unrelated representation content.

\section{Methodology}
\label{sec:methodology}

\begin{figure}[t]
\centering
\includegraphics[width=1.0\columnwidth]{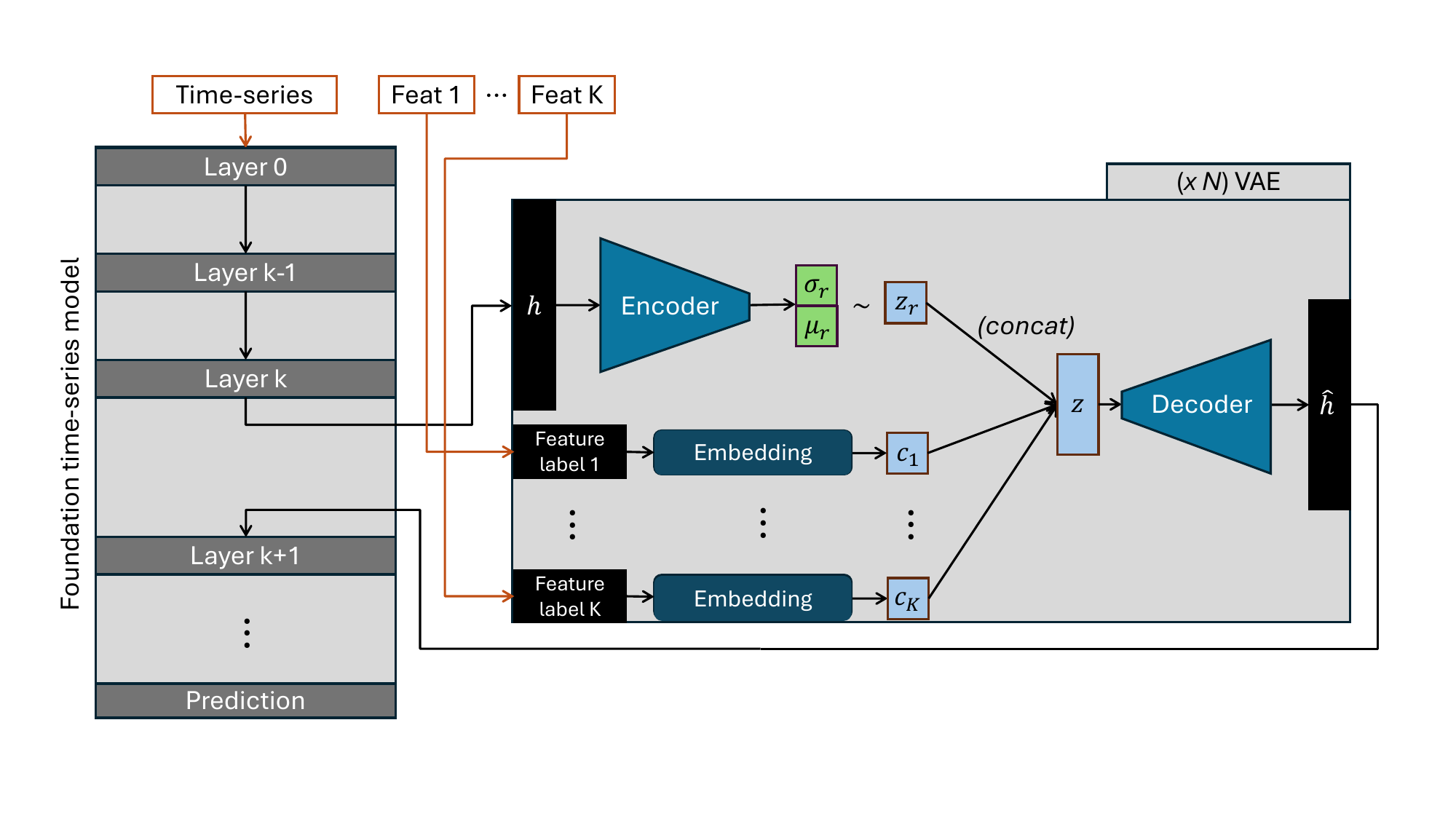}
\caption{Architecture of the property editor. At layer \(k\) of a generic model under analysis, one position-specific VAE encodes the hidden representation \(h\) at each patch position into a residual variable \(z_r\) and reconstructs it using \(z_r\) and categorical property embeddings. During intervention, we replace selected embeddings while keeping \(z_r\) fixed. The edited representation \(\hat{h}\) is passed through the remaining frozen layers.}
\label{fig:methodology:1}
\end{figure}

The $\beta$-VAE balances hidden-state reconstruction against KL regularization. Increasing $\beta$ constrains the continuous latent channel, potentially at a cost to reconstruction fidelity \cite{higgins2017beta}. Motivated by this trade-off, we use a decoder-conditioned editor (Figure~\ref{fig:methodology:1}). Its encoder maps each hidden-state patch to a residual variable $z_r$, and its decoder reconstructs the patch from $z_r$ and learned categorical embeddings. The rate label can then be replaced without resampling the residual code.

Table~\ref{tab:feature_abstraction_levels} summarizes the two rate targets. Synthetic sinusoids support a direct spectral test, whereas synthetic ECGs test whether the same editing mechanism can control the repetition rate of a more structured waveform. The datasets and editors include additional sources of variation and conditioning labels, treated here as non-rate factors. We restrict the analysis to frequency and BPM.

\begin{table}[t]
\centering
\small
\begin{tabular}{@{}lll@{}}
\toprule
Dataset & Rate & Target values \\
\midrule
Sinusoids & Dominant frequency & 12, 24 Hz \\
Synthetic ECGs & Heart rate & 100, 120 BPM \\
\bottomrule
\end{tabular}
\caption{Rate variables retained in the present analysis.}
\label{tab:feature_abstraction_levels}
\end{table}

\subsection{Datasets}
We deliberately use synthetic signals to isolate the target temporal property under controlled generative conditions, avoiding confounding factors and the lack of ground-truth counterfactuals inherent in real-world data.

\paragraph{Synthetic sinusoid generation.}
We generate synthetic sinusoidal signals with two carrier frequencies, 12 Hz and 24 Hz, associated with binary labels \(y_f \in {0,1}\), respectively. For each carrier frequency, phase and amplitude modulation are systematically varied by assigning all combinations of phase \(\phi \in {0,\frac{\pi}{2}}\) and envelope frequency \(f_e \in {0,3}\) Hz.

Each signal of length \(L\) is generated over
\begin{equation}
t_n=\frac{n}{f_s}, \qquad n=0,\ldots,L-1,
\end{equation}
as
\begin{equation}
x_n=A e_n\sin\left(2\pi f_{y_f}t_n+\phi\right)+c+\epsilon_n
\end{equation}
where \(f_{y_f}\) is the carrier frequency associated with label \(y_f\), and \(\phi\) the phase. The amplitude \(A\), offset \(c\), and noise standard deviation \(\sigma\) are independently sampled from predefined uniform ranges, while
\begin{equation}
\epsilon_n\sim\mathcal{N}(0,\sigma^2).
\end{equation}
When amplitude modulation is enabled, the envelope is defined as
\begin{equation}
e_n=1+d\sin(2\pi f_e t_n),
\end{equation}
where \(d\) is a randomly sampled modulation depth and \(f_e\) is the envelope frequency; otherwise \(e_n=1\). This procedure introduces variability in amplitude, offset, noise, and modulation depth while preserving the label--dependent frequency characteristics. The generated signals and their corresponding parameters were stored as metadata and divided into training (70\%), validation (15\%), and test (15\%) sets, for a total of 2,000 signals.

\paragraph{Synthetic ECG generation.}
Synthetic ECG signals were generated using a simplified implementation of the original ECGSYN model provided by \texttt{NeuroKit2} \cite{1186732, Makowski2021neurokit}. Each signal was defined by the latent parameter vector 
\begin{equation}
\boldsymbol{\theta}=(y_b,\epsilon,a_{i0},a_{i2},a_{i4},b_{i4}),
\end{equation}
where \(y_b\) specifies the heart-rate class, \(\epsilon\) represents Gaussian noise, while  \(a_{i0}, a_{i2}, a_{i4}\), and \(b_{i4}\) control other morphological characteristics. For each \(y_b\in\{0,1\}\), the continuous noise and morphology parameters were independently sampled from predefined uniform ranges, and the waveform was generated as \(\mathbf{x}\sim p(\mathbf{x}\mid\boldsymbol{\theta})\). Although the original ECGSYN formulation includes additional parameters controlling the positions, amplitudes, and widths of the ECG components, these were kept fixed at their default configured values in this study. As with the sinusoid dataset, the generated signals and their parameters (e.g., beats per minute - BPM) were stored and divided into training (70\%), validation (15\%), and test (15\%) sets, for a total of 4,000 signals.

\begin{figure*}[!t]
\centering
\includegraphics[width=1.95\columnwidth]{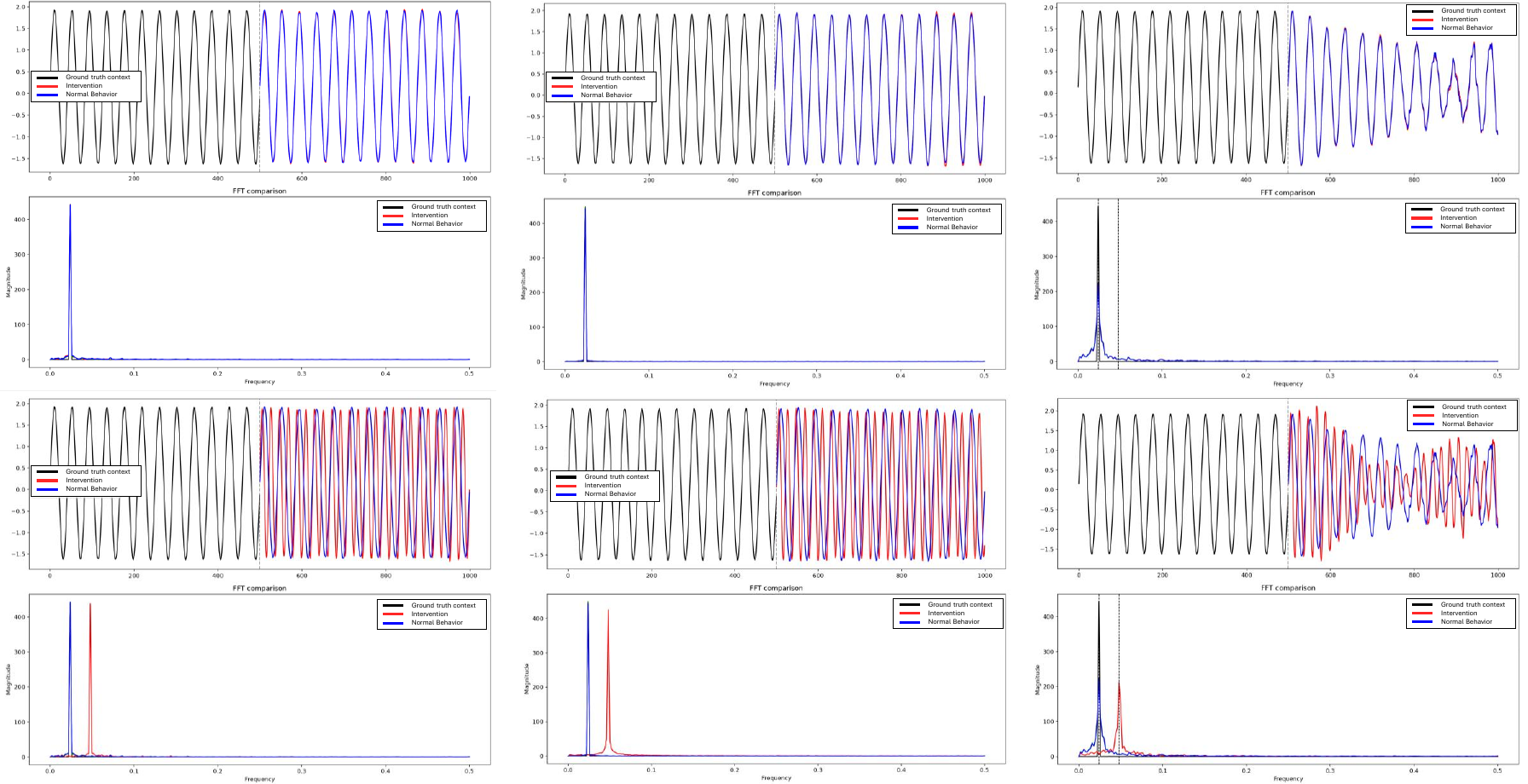}
\caption{ Visual comparison of the three models: Chronos-2 (left), TimesFM (center), and Sundial (right). Rows alternate between time-series representations and their corresponding Fast Fourier Transforms (FFTs). Black indicates the ground-truth context, blue represents normal behavior, and red denotes the intervention. The intervention increases the frequency from 12 Hz to 24 Hz. }
\label{fig:experiments:2}
\end{figure*}

\subsection{Decoder-Conditioned $\beta$-VAE for Representation Editing}

We implemented $E_R$ as a variational autoencoder whose decoder is conditioned
on categorical property labels. Given an input representation
$h \in \mathbb{R}^{d}$ and labels $y=\{y_1,\ldots,y_k\}$, the encoder estimates
a Gaussian posterior over a continuous latent variable $z_r \in \mathbb{R}^{d'}$:
\begin{equation}
    q_{\phi}(z_r \mid h)
    =
    \mathcal{N}\!\left(
        \mu_{\phi}(h),
        \operatorname{diag}\!\left(\sigma_{\phi}^{2}(h)\right)
    \right).
\end{equation}

The posterior parameters are obtained from the encoder representation
$h_{enc}=\operatorname{Encoder}_{\phi}(h)$ with weights \(W\) and biases \(b\):
\begin{equation}
    \mu_{\phi}(h)=W_{\mu}h_{enc}+b_{\mu},
    \;\;
    \log \sigma_{\phi}^{2}(h)
    =
    W_{\log \sigma^{2}}h_{enc}+b_{\log \sigma^{2}}.
\end{equation}

Using the reparameterization trick,
\begin{equation}
    z_r
    =
    \mu_{\phi}(h)
    +
    \epsilon \odot \sigma_{\phi}(h),
    \qquad
    \epsilon \sim \mathcal{N}(0,I).
\end{equation}

Each categorical label $y_c$ is mapped to a trainable embedding
$z_c=E_{Rc}[y_c]$. The decoder input is the concatenation
\begin{equation}
    z=[z_r;z_1;\ldots;z_k],
\end{equation}
and the reconstructed representation is
\begin{equation}
    \hat{h}
    =
    \operatorname{Decoder}_{\theta}
    \left(
        [z_r;E_{R1}[y_1];\ldots;E_{Rk}[y_k]]
    \right).
\end{equation}

Unlike a standard conditional VAE, the encoder depends only on $h$, while the decoder receives the labels directly through learned embeddings. Excluding the labels from the encoder encourages the residual latent code $z_r$ to capture the information required for reconstruction beyond the explicitly supplied categorical properties.

The model is trained with a reconstruction term and a
$\beta$-weighted KL-divergence:
\begin{equation}
    \mathcal{L}
    =
    \mathcal{L}_{\mathrm{rec}}(h,\hat{h})
    +
    \beta
    D_{\mathrm{KL}}
    \left(
        q_{\phi}(z_r \mid h)
        \,\|\, 
        \mathcal{N}(0,I)
    \right).
\end{equation}

\begin{table}[t]
    \centering
    \small
    \begin{tabular}{rcc}
        \toprule
        \textbf{Model} & \textbf{Architecture} & \textbf{Layer} \\
        \midrule
        Chronos-2 & Encoder-only & 12 (last)\\
        Sundial & Decoder-only & 12 (last)\\
        TimesFM & Decoder-only & 20 (last)\\
        \bottomrule
    \end{tabular}
    \caption{Architecture and extracted layer for each time-series foundation model.}
    \label{tab:model_layers}
\end{table}

Specifically, we perform inference using the three models and extract the hidden representations from their final encoder or decoder layer depending on the model architecture, as shown in Table~\ref{tab:model_layers}. The resulting sequence embeddings have shape $[N,L,d]$, where $N$ is the number of time series, $L$ is the number of patches (or sequence tokens), and $d$ is the embedding dimension, where a separate model is trained for each token position ($L$) \footnote{Sequence length $L$ and embedding dimension $d$ vary across foundational models.}. Thus, for each token position $t\in L$, the model is trained on
\begin{equation}
H_t \in \mathbb{R}^{N \times d}.
\end{equation}
This position-specific design is important because embeddings at different temporal positions may follow distinct distributions and encode different semantic or temporal roles. In contrast, a single editor shared across all positions would implicitly assume that the same transformation is appropriate throughout the sequence, potentially obscuring position-dependent structure.

After training, representation editing can be performed by keeping the continuous latent component $z_r$ fixed while changing one or more categorical labels before decoding. This produces an edited reconstruction in the embedding space, where the modified label embeddings guide the decoder toward the desired feature configuration. In this way, the PETS-FMR architecture provides controlled labels through categorical embeddings, while the continuous latent variable captures the remaining variation.

\subsection{Interventions on Sinusoidal Signals}
We evaluate representation editing on sinusoidal signals by intervening on the dominant frequency ($y_f$). For each sample, we modify the target frequency label to a destination state and decode the edited representation. We consider all possible transitions between the two frequency states, $12$ Hz and $24$ Hz, including both state-preserving and state-changing interventions.

\paragraph{Metrics}
We calculated the dominant frequency for each signal after mean removal using Hann-windowed spectral analysis. We identified the dominant non-DC frequency from the FFT magnitude spectrum and refined it using local peak interpolation.

For each transition, we measure the dominant frequency before ($R(x)$) and after ($R(\tilde{x})$) editing. For each paired sample $i$, we report the mean paired frequency shift
\begin{equation}
\Delta_f = \frac{1}{n}\sum_{i=1}^{n} \delta_i,
\end{equation}
where $\delta_i$ is the frequency shift, defined as
\begin{equation}
\delta_i = R(\tilde{x}_i) - R(x_i).
\end{equation}

Across-sample variability is quantified by the sample standard deviation of the paired frequency shifts,
\begin{equation}
\sigma_{\Delta_f}
=
\sqrt{
\frac{1}{n-1}
\sum_{i=1}^{n}
\left(\delta_i-\Delta_f\right)^2
}.
\end{equation}

State-preserving transitions ($12 \rightarrow 12$ Hz and $24 \rightarrow 24$ Hz) are expected to yield values of $\Delta_f$ close to zero, whereas state-changing transitions are expected to yield frequency shifts of approximately $+12$ Hz ($12 \rightarrow 24$ Hz) and $-12$ Hz ($24 \rightarrow 12$ Hz).

\subsection{Interventions on Realistic Synthetic ECG Signals}
We evaluate representation editing on realistic synthetic ECG signals by intervening on heart rate, expressed in beats per minute (BPM, $y_b$). For each sample, we replace the source BPM label with a destination label, then decode the edited representation to obtain the corresponding edited ECG.

\paragraph{BPM Estimation.}
Heart rate was estimated from robustly detected R-peaks. Given R-peak locations $\{r_i\}_{i=1}^{N}$ and sampling rate $f_s$, RR intervals (time duration between the peaks of two consecutive ECG R-waves) were computed as
\begin{equation}
    RR_i = \frac{r_{i+1}-r_i}{f_s}.
\end{equation}
We discarded intervals outside the valid range and removed outliers using a median absolute deviation filter when sufficient intervals were available. Beat-level heart rate was then computed as
\begin{equation}
    \mathrm{BPM}_i = \frac{60}{RR_i}.
\end{equation}
For each ECG segment, we obtained the robust segment-level estimate
\begin{equation}
    \widehat{\mathrm{BPM}} = \frac{60}{\operatorname{median}(RR_i)}.
\end{equation}
We computed this estimate for the original and intervened ECG signals to quantify heart-rate changes induced by the intervention.

\subsection{Probing Property Information in the Editor}

To investigate where dominant frequency information is represented inside the property editor \(E_R\), we perform a probing analysis on the internal representations of the Chronos-2 editor for sinusoidal signals. We train linear probes to predict the binary dominant frequency label \(y_f\) from the original representation \(h\) and the reconstructed representation \(\hat{h}\). For the frequency-specific latent representation \(c_f\), we employ a one-hidden-layer MLP (MLP-1) probe, while for the residual latent representation \(z_r\), we evaluate MLP probes with one, two, and three hidden layers (MLP-1, MLP-2, and MLP-3, respectively).

This setup tests whether dominant frequency information is present in the input representation, preserved after reconstruction, and recoverable from the frequency-specific and residual latent representations. In particular, evaluating probes of increasing complexity on \(z_r\) allows us to assess whether frequency information remains recoverable through progressively more expressive non-linear mappings. Near-random classification accuracy on \(z_r\) across all three probes indicates that the evaluated probing architectures do not readily recover dominant frequency information.

\begin{table*}[t]
\centering
\scriptsize
\setlength{\tabcolsep}{10pt}
\renewcommand{\arraystretch}{1.0}
\begin{tabular}{crlccc}
\toprule
State variable & State transition (Hz) & Chronos-2 $\Delta$ & TimesFM $\Delta$ & Sundial $\Delta$ \\
\midrule

Dominant Frequency ($y_f$) & 12 $\!\to\!$ 12 & -0.000 $\pm$ 0.003 & \textbf{0.000 $\pm$ 0.002} & 0.000 $\pm$ 0.023 \\
 & 12 $\!\to\!$ 24 & \textbf{12.053 $\pm$ 0.014} & 11.860 $\pm$ 0.014 & 11.981 $\pm$ 0.071 \\
 & 24 $\!\to\!$ 12 & \textbf{-12.053 $\pm$ 0.013} & -11.859 $\pm$ 0.014 & -11.979 $\pm$ 0.073 \\
 & 24 $\!\to\!$ 24 & -0.000 $\pm$ 0.003 & \textbf{0.000 $\pm$ 0.002} & 0.000 $\pm$ 0.016 \\
\bottomrule
\end{tabular}
\caption{Mean paired shift and sample standard deviation across state transitions for Dominant Frequency. Bold indicates the smallest combined deviation from the expected shift.}
\label{tab:state_transition_delta_summary}
\end{table*}

\section{Experiments}

\subsection{Hyperparameter Optimization}
\label{sec:hyperparameter-optimization}

Hyperparameters were optimized independently for each token position
using Optuna (TPE sampler, seed 42), with 30 trials minimizing the
best total validation loss. The search space comprised hidden dimension
$H \in \{2,4,8,16,32,64,128,256,512\}$; residual latent dimension
$D_r$ and embedding dimensions $D_{y_a},D_{y_e} \in
\{2,4,8,16,32,64\}$; $D_{y_b} \in \{2,4,8,16\}$;
dropout $p \in [0,0.4]$ (linear); LeakyReLU slope
$\alpha \in [0.001,0.2]$ (log); batch size
$B \in \{128,256,512\}$; learning rate
$\eta \in [10^{-5},3\times10^{-3}]$ (log);
KL coefficient $\beta_{\mathrm{KL}} \in [0.1,1.0]$ (log);
and gradient clipping norm $c_{\mathrm{grad}} \in \{0.5,1,2\}$.
Weight decay was fixed at $10^{-6}$, with 100 training epochs per trial.

\begin{figure}[t]
\centering
\includegraphics[width=0.85\columnwidth]{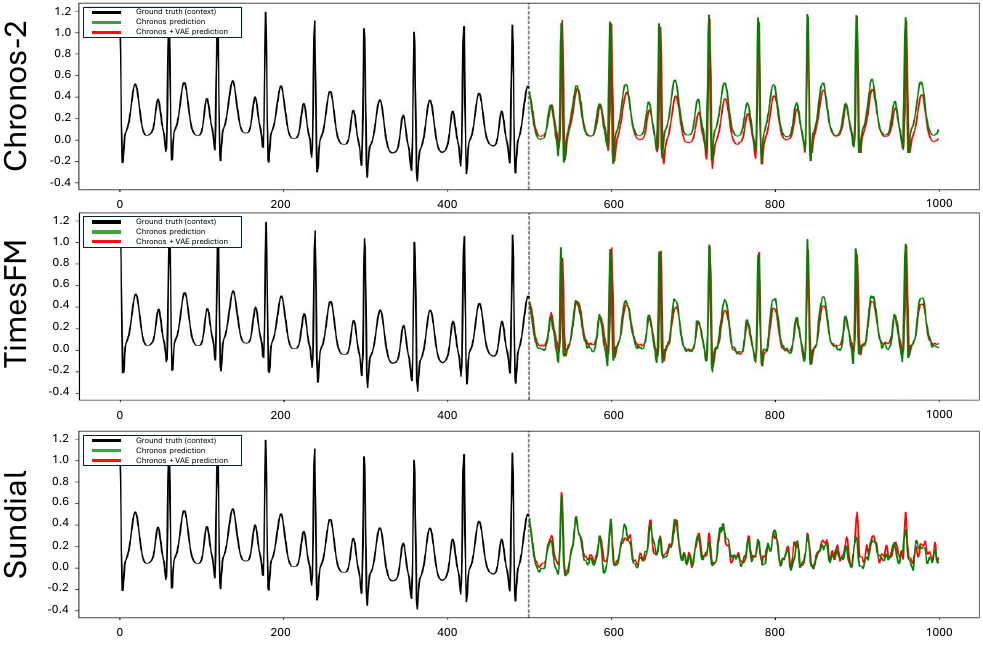}
\caption{Forecast and reconstruction quality on synthetic ECG signals. \textbf{Black} shows the observed context, \textbf{\textcolor{olive}{green}} shows the unedited backbone output, and \textbf{\textcolor{red}{red}} shows the output after passing the selected hidden state through the editor with unchanged labels. Chronos-2 and TimesFM preserve ECG morphology more accurately than Sundial under this setup.}
\label{fig:experiments:1}
\end{figure}

\begin{figure}[!t]
\centering
\includegraphics[width=0.95\columnwidth]{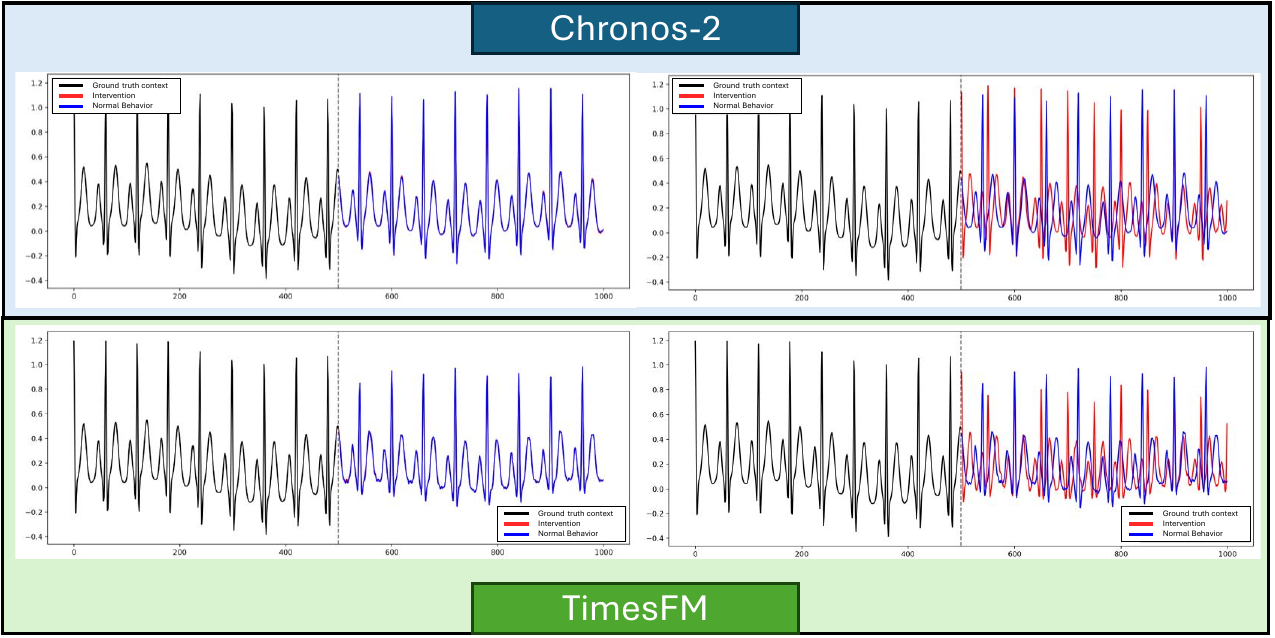}
\caption{Visual comparison of Chronos-2 (top) and TimesFM (bottom). The left column shows predictions without intervention, while the right column illustrates the effect of an intervention that increases the heart rate.}
\label{fig:experiments:3}
\end{figure}

\subsection{Interventions on Sinusoidal Signals}
Figure~\ref{fig:experiments:2} shows that Chronos-2 and TimesFM can accurately reproduce the sinusoidal patterns, whereas Sundial struggles to do so. In particular, Sundial's FFT shows substantial noise around the dominant frequency, and the dominant frequency's magnitude is also noticeably weaker. Moreover, even without intervention, Sundial's predictions show reduced amplitude, an issue that the intervention appears to exacerbate further. However, all models successfully preserve the original frequency, and PETS-FMR framework effectively enables its modification through intervention.

In fact, Table~\ref{tab:state_transition_delta_summary} shows that frequency edits closely align with the expected $\pm 12\,\mathrm{Hz}$ shifts, while state-preserving transitions exhibit negligible deviations from zero. Chronos-2 and TimesFM generally demonstrate lower variability than Sundial. In particular, TimesFM provides more consistent frequency preservation with minimal variability, whereas Chronos-2 most closely matches the target frequency shifts. Although Sundial exhibits greater variability, its mean frequency shifts remain close to the intended values.

\begin{table}[t]
\centering
\small
\resizebox{8cm}{!}{ 
\begin{tabular}{@{}c c r c c c c@{}}
\toprule
Source $y_b$ & Target $y_b$ & Src BPM & Dst BPM & $\Delta$ BPM & Effect \\
\midrule
0 & 0 & 100.00 & 100.00 & 0.00 & Stable \\
0 & 1 & 100.00 & 120.00 & +20.00 & Increase \\
1 & 0 & 120.00 & 100.00 & -20.00 & Decrease \\
1 & 1 & 120.00 & 120.00 & 0.00 & Stable \\
\bottomrule
\end{tabular}
}
\caption{Summary of BPM intervention effects at the selected encoder/decoder block. Results are the same for both Chronos-2 and TimesFM models, and grouped by the BPM label $y_b$. When $y_b=0$, the BPM is 100; otherwise, the BPM is 120.}
\label{tab:encoder_block_11_bpm_summary}
\end{table}

\subsection{Interventions on Realistic Synthetic ECG Signals}
Figure~\ref{fig:experiments:1} shows that Chronos-2 and TimesFM preserve ECG morphology during reconstruction, whereas Sundial does not. Consequently, we exclude Sundial from the ECG intervention experiments. Figure~\ref{fig:experiments:3} demonstrates that our framework effectively increases the heart rate in both Chronos-2 and TimesFM.

Table~\ref{tab:encoder_block_11_bpm_summary} shows that changing \(y_b\) produces the expected \(\pm20\) BPM shift, while keeping the source and target labels unchanged preserves the original BPM.

\subsection{Probing Property Information in the Editor}
\begin{table}[htbp]
\centering
\small
\begin{tabular}{ccccccc}
\toprule
Modules $\backslash$ Tasks & \multicolumn{2}{c}{$y_f$} \\
& Mean $\pm$ Std & Median \\
\midrule
\(h\) (linear)  & \(1.0000 \pm 0.0000\) & 1.0000 \\
\(\hat{h}\) (linear) & \(0.9999 \pm 0.0004\) & 1.0000 \\
\midrule
\(z_r\) (MLP-1) & \(0.5008 \pm 0.0315\) & 0.5000 \\
\(z_r\) (MLP-2) & \(0.4950 \pm 0.0238\) & 0.4967 \\
\(z_r\) (MLP-3) & \(0.5018 \pm 0.0273\) & 0.5000 \\
\midrule
\(c_f\) (MLP-1) & \(1.0000 \pm 0.0000\) & 1.0000 \\
\bottomrule
\end{tabular}%
\caption{Probe accuracy summary on the test split. $y_f$ is the binary task to separate frequencies $(12,24~\mathrm{Hz})$. $h$ is the original representation, $\hat{h}$ its reconstruction with unchanged labels, and $z_r$ is the residual encoding of $h$
(see Figure \ref{fig:methodology:1} for further structural details). 
$h$ and $\hat{h}$ are evaluated using linear probes, \(c_f\) with one-hidden-layer MLP probe, while $z_r$ is evaluated using a one, two and three-hidden-layer MLP probes.}
\label{tab:probe-metrics-test}
\end{table}

We adopt a minimal $\beta$-VAE design and analyze where property information is recoverable within the property editor $E_R$.

Table \ref{tab:probe-metrics-test} shows that the controlled label is already present in the input representation $h$, as reflected by the high linear-probe accuracies, and is preserved in the reconstructed representation $\hat{h}$. 

The resulting accuracies obtained from $z_r$ are close to the random baseline across all probe complexities. Therefore, under the evaluated one-hidden-layer MLP probe, the target labels are not readily recoverable from the residual representation.

Overall, these findings suggest that an apparent separation between categorical conditioning information and the residual latent channel, despite the absence of an explicit disentanglement objective. The PETS-FMR model also supports controlled representation interventions as a diagnostic for testing whether interpretable internal properties can be manipulated in a targeted manner.

\section{Conclusion}
We model property editing as a representation-level intervention operator that abstracts over activation steering, concept-vector interventions, and interchange interventions, while allowing nonlinear or learned edits beyond additive steering directions. 
Our experiments show that interpretable signal properties can be controlled through such representation-level interventions. On sinusoidal signals, we edit the dominant frequency with high precision, with observed output shifts closely matching the expected intervention effects. On realistic synthetic ECG signals, Chronos-2 and TimesFM support reliable interventions on heart rate. These results indicate that the proposed PETS-FMR editor can manipulate both simple signal characteristics, such as the dominant frequency, and more complex rate-related properties, such as heart rate in synthetic ECG signals.

The probing analysis further suggests a separation between the controlled labels and the residual representation. The original hidden state $h$ and the reconstructed representation $\hat{h}$ retain strong information about the controlled attributes, while the residual component $z_r$ remains close to chance across all tasks under the evaluated nonlinear probe. This indicates that the controlled labels are not readily recoverable from the residual channel under that probe.

\section{Limitations and Future Work}
Overall, these findings provide evidence that time-series foundation models contain manipulable internal structure that controlled representation editing can expose. 
The results also highlight important limitations: controllability depends on the backbone model's ability to represent the signal faithfully, the experiments use synthetic datasets and binary property values, and near-chance probe accuracy does not establish that the residual code contains no property-related information. 
Moreover, even if we can visually confirm that our intervention does not radically change the data distribution, this study did not formally assess the statistical equivalence of the input and output distributions.

Future work should include formal statistical testing to assess potential differences between the input and output distributions. Further research should also extend the evaluation to real-world datasets, continuous property values, additional backbone layers, and editor architectures with shared parameters across hidden-state positions.

\bibliography{aaai2027}

@inproceedings{vaswani2017attention,
  title     = {Attention Is All You Need},
  author    = {Vaswani, Ashish and Shazeer, Noam and Parmar, Niki and Uszkoreit, Jakob and Jones, Llion and Gomez, Aidan N. and Kaiser, {\L}ukasz and Polosukhin, Illia},
  booktitle = {Advances in Neural Information Processing Systems},
  volume    = {30},
  pages     = {5998--6008},
  year      = {2017}
}

@inproceedings{ravfogel2020null,
  title = {Null It Out: Guarding Protected Attributes by Iterative Nullspace Projection},
  author = {Ravfogel, Shauli and Elazar, Yanai and Gonen, Hila and Twiton, Michael and Goldberg, Yoav},
  booktitle = {Proceedings of the 58th Annual Meeting of the Association for Computational Linguistics},
  pages = {7237--7256},
  year = {2020},
  publisher = {Association for Computational Linguistics},
  doi = {10.18653/v1/2020.acl-main.647}
}

@inproceedings{belrose2023leace,
  title = {{LEACE}: Perfect Linear Concept Erasure in Closed Form},
  author = {Belrose, Nora and Schneider-Joseph, David and Ravfogel, Shauli and Cotterell, Ryan and Raff, Edward and Biderman, Stella},
  booktitle = {Advances in Neural Information Processing Systems},
  year = {2023},
  url = {https://arxiv.org/abs/2306.03819}
}

@misc{casademunt2025caft,
  title = {Steering Out-of-Distribution Generalization with Concept Ablation Fine-Tuning},
  author = {Casademunt, Helena and Juang, Caden and Karvonen, Adam and Marks, Samuel and Rajamanoharan, Senthooran and Nanda, Neel},
  year = {2025},
  eprint = {2507.16795},
  archivePrefix = {arXiv},
  primaryClass = {cs.LG},
  url = {https://arxiv.org/abs/2507.16795}
}

@misc{pagani2026chronos,
  title = {Preliminary Insights in Chronos Frequency Data Understanding and Reconstruction},
  author = {Pagani, Alessandro and Cominelli, Marco and Han, Liying and Dong, Gaofeng and Benini, Sergio and Gringoli, Francesco and Savardi, Mattia and Srivastava, Mani B. and Bihl, Trevor and Blasch, Erik P. and Brigham, Daniel O. and Combs, Kara and Kaplan, Lance M. and Cerutti, Federico},
  year = {2026},
  eprint = {2605.06361},
  archivePrefix = {arXiv},
  primaryClass = {cs.LG},
  url = {https://arxiv.org/abs/2605.06361}
}

@inproceedings{subramani2022steering,
  title = {Extracting Latent Steering Vectors from Pretrained Language Models},
  author = {Subramani, Nishant and Suresh, Nivedita and Peters, Matthew},
  booktitle = {Findings of the Association for Computational Linguistics: ACL 2022},
  pages = {566--581},
  year = {2022},
  publisher = {Association for Computational Linguistics},
  doi = {10.18653/v1/2022.findings-acl.48}
}

@misc{turner2023activation,
  title = {Steering Language Models With Activation Engineering},
  author = {Turner, Alexander Matt and Thiergart, Lisa and Leech, Gavin and Udell, David and Vazquez, Juan J. and Mini, Ulisse and MacDiarmid, Monte},
  year = {2023},
  eprint = {2308.10248},
  archivePrefix = {arXiv},
  primaryClass = {cs.CL},
  url = {https://arxiv.org/abs/2308.10248}
}

@inproceedings{rimsky2024caa,
  title = {Steering Llama 2 via Contrastive Activation Addition},
  author = {Rimsky, Nina and Gabrieli, Nick and Schulz, Julian and Tong, Meg and Hubinger, Evan and Turner, Alexander},
  booktitle = {Proceedings of the 62nd Annual Meeting of the Association for Computational Linguistics},
  pages = {15504--15522},
  year = {2024},
  publisher = {Association for Computational Linguistics},
  url = {https://aclanthology.org/2024.acl-long.828/}
}

@misc{zou2023representation,
  title = {Representation Engineering: A Top-Down Approach to AI Transparency},
  author = {Zou, Andy and Phan, Long and Chen, Sarah and Campbell, James and Guo, Phillip and Ren, Richard and Pan, Alexander and Yin, Xuwang and Mazeika, Mantas and Dombrowski, Ann-Kathrin and Goel, Shashwat and Li, Nathaniel and Byun, Michael J. and Wang, Zifan and Mallen, Alex and Basart, Steven and Koyejo, Sanmi and Song, Dawn and Fredrikson, Matt and Kolter, J. Zico and Hendrycks, Dan},
  year = {2023},
  eprint = {2310.01405},
  archivePrefix = {arXiv},
  primaryClass = {cs.LG},
  url = {https://arxiv.org/abs/2310.01405}
}

@inproceedings{stolfo2025instruction,
  title = {Improving Instruction-Following in Language Models through Activation Steering},
  author = {Stolfo, Alessandro and Balachandran, Vidhisha and Yousefi, Safoora and Horvitz, Eric and Nushi, Besmira},
  booktitle = {International Conference on Learning Representations},
  year = {2025},
  url = {https://arxiv.org/abs/2410.12877}
}

@inproceedings{lee2025cast,
  title = {Programming Refusal with Conditional Activation Steering},
  author = {Lee, Bruce W. and Padhi, Inkit and Ramamurthy, Karthikeyan Natesan and Miehling, Erik and Dognin, Pierre and Nagireddy, Manish and Dhurandhar, Amit},
  booktitle = {International Conference on Learning Representations},
  year = {2025},
  note = {Spotlight},
  url = {https://arxiv.org/abs/2409.05907}
}

@misc{hao2025cae,
  title = {Patterns and Mechanisms of Contrastive Activation Engineering},
  author = {Hao, Yixiong and Panda, Ayush and Shabalin, Stepan and Ali, Sheikh Abdur Raheem},
  year = {2025},
  eprint = {2505.03189},
  archivePrefix = {arXiv},
  primaryClass = {cs.AI},
  url = {https://arxiv.org/abs/2505.03189}
}

@inproceedings{geiger2021causal,
  title = {Causal Abstractions of Neural Networks},
  author = {Geiger, Atticus and Lu, Hanson and Icard, Thomas and Potts, Christopher},
  booktitle = {Advances in Neural Information Processing Systems},
  year = {2021},
  url = {https://proceedings.neurips.cc/paper/2021/hash/4f5c422f4d49a5a807eda27434231040-Abstract.html}
}

@inproceedings{geiger2024das,
  title = {Finding Alignments Between Interpretable Causal Variables and Distributed Neural Representations},
  author = {Geiger, Atticus and Wu, Zhengxuan and Potts, Christopher and Icard, Thomas and Goodman, Noah D.},
  booktitle = {Proceedings of the Third Conference on Causal Learning and Reasoning},
  volume = {236},
  pages = {160--187},
  year = {2024},
  publisher = {PMLR},
  url = {https://proceedings.mlr.press/v236/geiger24a.html}
}

@inproceedings{gat2022latent,
  title = {Latent Space Explanation by Intervention},
  author = {Gat, Itai and Lorberbom, Guy and Schwartz, Idan and Hazan, Tamir},
  booktitle = {Proceedings of the AAAI Conference on Artificial Intelligence},
  volume = {36},
  number = {1},
  pages = {679--687},
  year = {2022},
  doi = {10.1609/aaai.v36i1.19948}
}

@misc{hernandez2024remedi,
  title = {Inspecting and Editing Knowledge Representations in Language Models},
  author = {Hernandez, Evan and Li, Belinda Z. and Andreas, Jacob},
  year = {2024},
  note = {COLM},
  eprint = {2304.00740},
  archivePrefix = {arXiv},
  primaryClass = {cs.CL},
  url = {https://arxiv.org/abs/2304.00740}
}

@inproceedings{wu2024reft,
  title = {{ReFT}: Representation Finetuning for Language Models},
  author = {Wu, Zhengxuan and Arora, Aryaman and Wang, Zheng and Geiger, Atticus and Jurafsky, Dan and Manning, Christopher D. and Potts, Christopher},
  booktitle = {Advances in Neural Information Processing Systems},
  year = {2024},
  url = {https://arxiv.org/abs/2404.03592}
}

@inproceedings{kong2024recontrol,
  title = {Aligning Large Language Models with Representation Editing: A Control Perspective},
  author = {Kong, Lingkai and Wang, Haorui and Mu, Wenhao and Du, Yuanqi and Zhuang, Yuchen and Zhou, Yifei and Song, Yue and Zhang, Rongzhi and Wang, Kai and Zhang, Chao},
  booktitle = {Advances in Neural Information Processing Systems},
  year = {2024},
  url = {https://arxiv.org/abs/2406.05954}
}

@article{Makowski2021neurokit,
    author = {Dominique Makowski and Tam Pham and Zen J. Lau and Jan C. Brammer and Fran{\c{c}}ois Lespinasse and Hung Pham and Christopher Schölzel and S. H. Annabel Chen},
    title = {{NeuroKit}2: A Python toolbox for neurophysiological signal processing},
    journal = {Behavior Research Methods},
    volume = {53},
    number = {4},
    pages = {1689--1696},
    publisher = {Springer Science and Business Media {LLC}},
    doi = {10.3758/s13428-020-01516-y},
    url = {https://doi.org/10.3758%2Fs13428-020-01516-y},
    year = 2021,
    month = {feb}
}

@ARTICLE{1186732,
  author={McSharry, P.E. and Clifford, G.D. and Tarassenko, L. and Smith, L.A.},
  journal={IEEE Transactions on Biomedical Engineering}, 
  title={A dynamical model for generating synthetic electrocardiogram signals}, 
  year={2003},
  volume={50},
  number={3},
  pages={289-294},
  doi={10.1109/TBME.2003.808805}}

@misc{garza2024timegpt1,
      title={TimeGPT-1}, 
      author={Azul Garza and Cristian Challu and Max Mergenthaler-Canseco},
      year={2024},
      eprint={2310.03589},
      archivePrefix={arXiv},
      primaryClass={cs.LG},
      url={https://arxiv.org/abs/2310.03589}, 
}

@misc{gong2021astaudiospectrogramtransformer,
      title={AST: Audio Spectrogram Transformer}, 
      author={Yuan Gong and Yu-An Chung and James Glass},
      year={2021},
      eprint={2104.01778},
      archivePrefix={arXiv},
      primaryClass={cs.SD},
      url={https://arxiv.org/abs/2104.01778}, 
}

@article{10.1093/bioinformatics/btab083,
    author = {Ji, Yanrong and Zhou, Zhihan and Liu, Han and Davuluri, Ramana V},
    title = {DNABERT: pre-trained Bidirectional Encoder Representations from Transformers model for DNA-language in genome},
    journal = {Bioinformatics},
    volume = {37},
    number = {15},
    pages = {2112-2120},
    year = {2021},
    month = {08},
    issn = {1367-4803},
    doi = {10.1093/bioinformatics/btab083},
    url = {https://doi.org/10.1093/bioinformatics/btab083},
    eprint = {https://academic.oup.com/bioinformatics/article-pdf/37/15/2112/57195892/btab083.pdf},
}

@InProceedings{pmlr-v235-das24c,
  title = 	 {A decoder-only foundation model for time-series forecasting},
  author =       {Das, Abhimanyu and Kong, Weihao and Sen, Rajat and Zhou, Yichen},
  booktitle = 	 {Proceedings of the 41st International Conference on Machine Learning},
  pages = 	 {10148--10167},
  year = 	 {2024},
  editor = 	 {Salakhutdinov, Ruslan and Kolter, Zico and Heller, Katherine and Weller, Adrian and Oliver, Nuria and Scarlett, Jonathan and Berkenkamp, Felix},
  volume = 	 {235},
  series = 	 {Proceedings of Machine Learning Research},
  month = 	 {21--27 Jul},
  publisher =    {PMLR},
  url = 	 {https://proceedings.mlr.press/v235/das24c.html}
}

@inproceedings{
liu2025sundial,
title={Sundial: A Family of Highly Capable Time Series Foundation Models},
author={Yong Liu and Guo Qin and Zhiyuan Shi and Zhi Chen and Caiyin Yang and Xiangdong Huang and Jianmin Wang and Mingsheng Long},
booktitle={Forty-second International Conference on Machine Learning},
year={2025},
url={https://openreview.net/forum?id=LO7ciRpjI5}
}

@article{ansari2025chronos2,
  title        = {Chronos-2: From Univariate to Universal Forecasting},
  author       = {Abdul Fatir Ansari and Oleksandr Shchur and Jaris Küken and Andreas Auer and Boran Han and Pedro Mercado and Syama Sundar Rangapuram and Huibin Shen and Lorenzo Stella and Xiyuan Zhang and Mononito Goswami and Shubham Kapoor and Danielle C. Maddix and Pablo Guerron and Tony Hu and Junming Yin and Nick Erickson and Prateek Mutalik Desai and Hao Wang and Huzefa Rangwala and George Karypis and Yuyang Wang and Michael Bohlke-Schneider},
  year         = {2025},
  url          = {https://arxiv.org/abs/2510.15821}
}

@inproceedings{hewitt-liang-2019-designing,
    title = "Designing and Interpreting Probes with Control Tasks",
    author = "Hewitt, John  and
      Liang, Percy",
    editor = "Inui, Kentaro  and
      Jiang, Jing  and
      Ng, Vincent  and
      Wan, Xiaojun",
    booktitle = "Proceedings of the 2019 Conference on Empirical Methods in Natural Language Processing and the 9th International Joint Conference on Natural Language Processing (EMNLP-IJCNLP)",
    month = nov,
    year = "2019",
    address = "Hong Kong, China",
    publisher = "Association for Computational Linguistics",
    url = "https://aclanthology.org/D19-1275/",
    doi = "10.18653/v1/D19-1275",
    pages = "2733--2743"
}

@article{belinkov-2022-probing,
    title = "Probing Classifiers: Promises, Shortcomings, and Advances",
    author = "Belinkov, Yonatan",
    journal = "Computational Linguistics",
    volume = "48",
    number = "1",
    month = mar,
    year = "2022",
    address = "Cambridge, MA",
    publisher = "MIT Press",
    url = "https://aclanthology.org/2022.cl-1.7/",
    doi = "10.1162/coli_a_00422",
    pages = "207--219"
}

@inproceedings{sohn2015learning,
  title     = {Learning Structured Output Representation using Deep Conditional Generative Models},
  author    = {Sohn, Kihyuk and Lee, Honglak and Yan, Xinchen},
  booktitle = {Advances in Neural Information Processing Systems},
  volume    = {28},
  year      = {2015}
}

@inproceedings{higgins2017beta,
  title     = {{$\beta$-VAE}: Learning Basic Visual Concepts with a Constrained Variational Framework},
  author    = {Higgins, Irina and Matthey, Loic and Pal, Arka and
               Burgess, Christopher P. and Glorot, Xavier and
               Botvinick, Matthew M. and Mohamed, Shakir and
               Lerchner, Alexander},
  booktitle = {International Conference on Learning Representations},
  year      = {2017}
}

@inproceedings{kim2018disentangling,
  title     = {Disentangling by Factorising},
  author    = {Kim, Hyunjik and Mnih, Andriy},
  booktitle = {Proceedings of the 35th International Conference on Machine Learning},
  series    = {Proceedings of Machine Learning Research},
  volume    = {80},
  pages     = {2649--2658},
  year      = {2018},
  publisher = {PMLR}
}

@inproceedings{chen2018isolating,
  title     = {Isolating Sources of Disentanglement in Variational Autoencoders},
  author    = {Chen, Ricky T. Q. and Li, Xuechen and
               Grosse, Roger B. and Duvenaud, David K.},
  booktitle = {Advances in Neural Information Processing Systems},
  volume    = {31},
  year      = {2018}
}

@inproceedings{kumar2018variational,
  title     = {Variational Inference of Disentangled Latent Concepts from Unlabeled Observations},
  author    = {Kumar, Abhishek and Sattigeri, Prasanna and
               Balakrishnan, Avinash},
  booktitle = {International Conference on Learning Representations},
  year      = {2018}
}

@inproceedings{locatello2019challenging,
  title     = {Challenging Common Assumptions in the Unsupervised Learning of Disentangled Representations},
  author    = {Locatello, Francesco and Bauer, Stefan and Lucic, Mario and
               R{\"a}tsch, Gunnar and Gelly, Sylvain and
               Sch{\"o}lkopf, Bernhard and Bachem, Olivier},
  booktitle = {Proceedings of the 36th International Conference on Machine Learning},
  series    = {Proceedings of Machine Learning Research},
  volume    = {97},
  pages     = {4114--4124},
  year      = {2019},
  publisher = {PMLR}
}

\end{document}